%% file: main.tex
\documentclass{article}

\PassOptionsToPackage{authoryear,round}{natbib}
\usepackage[preprint]{neurips_2026}

\usepackage[utf8]{inputenc}
\usepackage[T1]{fontenc}
\usepackage{amsmath,amssymb}
\usepackage{graphicx}
\usepackage{booktabs}
\usepackage{placeins}
\usepackage{array}
\usepackage{tabularx}
\usepackage{xcolor}
\usepackage{microtype}
\usepackage{nicefrac}
\usepackage{url}
\usepackage{hyperref}

\hypersetup{
  colorlinks=true,
  linkcolor=black,
  citecolor=black,
  urlcolor=black,
  pdfauthor={Jaden Moon, Yu Yvonne Wu, and Andrew T. Campbell},
  pdftitle={Beyond Arithmetic Averaging: Comparator-Aware Evaluation of Adaptive Routing for Wearable Heart-Rate Estimation},
  pdfsubject={Preprint manuscript}
}

\newenvironment{keywords}
{\par\smallskip\noindent\textbf{Keywords: }\ignorespaces}
{\par\medskip}

\title{Beyond Arithmetic Averaging: Comparator-Aware Evaluation of Adaptive Routing for Wearable Heart-Rate Estimation}

\author{
  Jaden Moon
  \And
  Yu Yvonne Wu
  \And
  Andrew T. Campbell
}

\begin{document}
\maketitle

\begin{abstract}
When a wearable heart-rate router outperforms arithmetic averaging, that
comparison alone cannot show whether segment-wise selection adds value beyond
a stronger fixed estimator. We present a comparator-aware offline evaluation
protocol comparing five procedures on labeled held-out segments: the
arithmetic-mean baseline, fixed learned bilateral fusion, the audited
lower-quantile router, a training-selected policy, and a label-informed oracle.
We apply it to the Multi-posture Asymmetry-aware Intelligent Bilateral
Observation (MAIBO) dataset: 57{,}797 bilateral photoplethysmography segments
from 1{,}086 participant identifiers. Mean absolute error is averaged within
participant--posture cells, across participants within posture, and equally
across lying, sitting, and standing. 
The audited router improved on averaging,
but fixed fusion achieved a slightly larger reduction (0.254 versus 0.239
beats per minute). 
The training-selected policy had 0.135 beats per minute
lower error than the audited router in the primary comparison; its
0.120-beat-per-minute advantage over fixed fusion was post hoc and remains
exploratory. 
In a separate known-truth simulation, simultaneous intervals
reduced incorrect supported conclusions but produced more unresolved outputs
and lower detection of adverse synthetic conditions than marginal intervals.
Thus, a weak baseline can over-credit one router, while failure of that router
does not rule out useful adaptive selection. Claims that adaptive complexity
adds value should require comparison with a prespecified fixed alternative and
a policy selected using development participants under the same held-out
estimand, followed by independent confirmation.
\end{abstract}


\section{Introduction}
\label{sec:introduction}

Photoplethysmography (PPG) supports heart-rate (HR) estimation in wearable
systems, but estimate quality varies with motion, sensing location, and sensor
contact \citep{bent2020wearable,charlton2022wearableppg}. Motion and contact can
differ between hands, so unilateral models may fail on different segments.
Bilateral recordings support four plausible estimates for each segment: the prediction from side 1,
the prediction from side 2, their arithmetic mean, and a learned
bilateral-fusion estimate. The \emph{arithmetic-mean baseline} is the unweighted
mean of the two unilateral predictions. \emph{Fixed learned bilateral fusion}
applies one joint model to the two learned side representations and returns its
estimate on every segment. The unilateral procedures retain local evidence,
arithmetic averaging weights their final outputs equally, and learned fusion
models interactions between the two sensing sites
\citep{chen2026bilateral,meier2024multisite}. Because all four estimates are
aligned to the same segment, their errors can be compared without changing the
observed data.

Segment-wise routing offers another way to use these estimates. When candidate
procedures make complementary errors, features available at prediction time may
identify segments on which one estimate is preferable to the others
\citep{kerschke2019selection}. A fitted router is a selector rather than a
fifth HR estimator: it chooses among the four candidate estimates without the
segment's reference HR. At prediction time, routing changes which recorded
candidate is returned rather than fitting or synthesizing a new estimate. The
audited lower-quantile router examined here
switches only when a pessimistic estimate of a candidate's gain over arithmetic
averaging exceeds a development-selected margin. This design is deliberately
selective. It is useful only when the candidates retain meaningful error
differences and the router's features predict those differences well enough to
identify beneficial switches. Rare switching can miss useful alternatives;
aggressive switching can replace a sound baseline with a worse candidate.

A joint bilateral model offers the main alternative. It can learn cross-side
interactions directly rather than choose among completed estimates, share
statistical strength across sensors, and express graded combinations beyond a
discrete candidate choice. Because
this study imposes no measured transmission, energy, or computational
constraint, routing is optional. A stronger fixed-fusion architecture could
learn when one side is unreliable and outperform every routing procedure tested
here. We therefore use fixed learned bilateral fusion as a required comparator
while treating it as one model, not the entire model class. The study asks a
narrower question: within the evaluated candidates and training procedures,
does segment-wise selection add evidence beyond always using this tested
bilateral model? A broader architecture search could change the ordering, but
this comparison tests whether the routing claim survives a materially stronger
fixed alternative.

That distinction changes the interpretation of routing results. A router may
beat arithmetic averaging because it sometimes selects a learned estimate that
would perform as well or better if used on every segment. Conversely, one
router may trail fixed fusion even when another procedure selected using
training participants performs better. We therefore use a comparator-aware,
offline evaluation protocol on labeled held-out data. The audit compares the
arithmetic-mean baseline, fixed learned bilateral fusion, the audited
lower-quantile router, a training-selected policy, and a label-informed oracle
on the same segments. The fitted procedures can predict without held-out
labels; the audit requires aligned candidate outputs and reference HR to
calculate paired errors. Candidate estimators, router settings, and policy
selection are fixed using development participants before held-out errors are
inspected. The transferable lesson is twofold: beating averaging
does not establish routing value beyond a stronger fixed estimator, and one
router's failure to establish that advantage does not make adaptive selection
ineffective.

The immediate user is a wearable-system developer or evaluator deciding
whether the evidence supports the audited router, a simpler fixed model, or
further investigation of another selection procedure. We apply the protocol to
the Multi-posture Asymmetry-aware Intelligent Bilateral Observation (MAIBO)
dataset, using 57{,}797 synchronized bilateral PPG segments from 1{,}086
participant identifiers across lying, sitting, and standing
\citep{chen2026maibo}. Development and evaluation participants are separated,
and MAE is averaged within participant--posture cells, across participants
within posture, and equally across postures. 
The audited router reduced MAE by 0.239 BPM relative to arithmetic averaging,
while fixed fusion reduced it by 0.254 BPM. 
The training-selected policy had 0.135 BPM lower MAE than the audited router in
the primary comparison. 
Its 0.120-BPM advantage over fixed fusion was post hoc and remains exploratory.
The audited-versus-selected difference had the same direction in each posture
analysis, although the posture populations overlap. A separate known-truth
simulation found that simultaneous intervals reduced
incorrect supported conclusions at the cost of more unresolved outputs and
lower adverse-condition detection. This simulation is separate from the
real-data ordering and evaluates the statistical conclusion rule rather than a
physiological mechanism.

This work makes three contributions. First, it presents a comparator-aware
evaluation protocol that separates development, prediction, and retrospective
audit while comparing five procedures under one participant-level estimand.
Second, it provides a participant-disjoint MAIBO diagnosis showing how the
choice of comparator changes the conclusion: the audited router improved on
averaging, and another training-selected procedure performed better within the
tested model set. The switching analysis turns the observed behavior into a
concrete hypothesis---conservative lower-quantile routing---for future testing.
Third, the known-truth simulation isolates a statistical trade-off:
simultaneous intervals improved joint reliability and reduced incorrect
supported conclusions at the cost of decisiveness and adverse-condition
detection. Posture-specific reporting also keeps condition-level behavior
visible. A single evidence hierarchy links these comparisons so that primary,
post hoc, robustness, and descriptive findings retain distinct interpretations.
Together, these contributions specify what the current evidence
supports and what independent data must confirm.

\section{Background and related work}
\label{sec:background}

\subsection{Multisite wearable PPG}
Photoplethysmography (PPG) measures pulse-related changes in optical
absorption and is widely used for wearable heart-rate estimation
\citep{allen2007ppg,charlton2022wearableppg}. Its accuracy can vary with
motion, device characteristics, skin--sensor coupling, and sensing location
\citep{bent2020wearable}. Motion-robust methods have therefore combined signal
decomposition, sparse reconstruction, and spectral tracking
\citep{zhang2015troika}, while learned models estimate heart rate directly from
PPG waveforms or representations. With synchronized measurements from more
than one site, a system can retain site-specific estimates and also form a
combined estimate. Prior multisite work has used signal-quality weighting and
cross-site information to improve robustness
\citep{meier2024multisite,chen2026bilateral}.

These choices differ in what information they combine and when. An
\emph{arithmetic mean} combines the final unilateral estimates without learning
cross-site interactions. A learned bilateral model can combine signals or
representations before returning one estimate. Segment-wise routing keeps a
finite candidate set and uses inference-time features to choose one estimate
for each segment. Routing can exploit complementary errors, but its output is
limited to candidates already in the set. A sufficiently capable joint model
may learn the same condition dependence and produce a better estimate directly.
Fixed learned bilateral fusion therefore provides the required comparator for
testing whether segment-wise selection adds value beyond a learned joint
estimate. This comparison separates selection gains from improvement already
available through joint estimation.

\subsection{Algorithm selection}
The algorithm-selection problem asks which member of a finite candidate set
should be applied to a particular instance
\citep{rice1976algorithm,kerschke2019selection}. Standard evaluations distinguish
a \emph{single best} fixed procedure, a learned selector, and a
\emph{virtual best} or per-instance oracle that retrospectively chooses the
lowest-loss candidate
\citep{bischl2016aslib,lindauer2019competitions}. These roles map directly onto
the present setting. Fixed learned bilateral fusion is the specified fixed comparator; the audited
lower-quantile router is a learned segment-level selector; and the
label-informed oracle provides a retrospective per-segment benchmark.

The training-selected policy adds a second selection level. Development data
are used first to choose a complete procedure---for example, a fixed candidate
or a particular routing family---and that frozen procedure then acts on held-out
segments. This differs from the segment-level choice made by a fitted router and
from the oracle's label-informed hindsight choice. Keeping these levels
separate prevents performance achieved by policy-family selection from being
misattributed to the audited router itself.

\subsection{Participant-level evaluation}
Wearable datasets commonly contain many correlated segments from each
participant. When the intended use concerns unseen participants, development
and evaluation should be separated by participant rather than by segment
\citep{saeb2017usecase}. Model and policy selection must also remain inside the
training partition; otherwise, reusing evaluation outcomes for selection can
produce optimistic performance estimates
\citep{varma2006nestedcv,cawley2010overfitting}. Because participants contribute
different numbers of segments, pooling all segment errors would also give more
weight to participants with longer retained recordings. Participant-macro
aggregation instead averages within each participant--posture cell before
averaging participants, and posture-specific reporting keeps lying, sitting,
and standing results visible rather than relying only on one overall mean.
Cluster resampling at the participant level preserves this repeated-measures
structure when forming paired uncertainty intervals
\citep{field2007clusterbootstrap}.

Together, these literatures leave one attribution question unresolved: when a
router beats arithmetic averaging, which part of the evaluated system deserves
credit? The gain may already be available from a stronger fixed candidate, may
come from the audited router, may be achieved by another procedure selected on
training participants, or may remain only as candidate-restricted hindsight
headroom. Answering that question requires matched candidate predictions and one common
held-out evaluation population. Section~\ref{sec:protocol} turns those
possibilities into direct comparisons on the same held-out segments.

\section{Comparator-aware evaluation protocol}
\label{sec:protocol}
\label{sec:method}

\subsection{Development, prediction, and retrospective audit}
\label{sec:protocol-information}

The evaluation protocol separates three stages that use different information.
During \emph{development}, reference heart rate from training participants is
available. It is used to fit the candidate estimators and routing procedures,
tune their hyperparameters and switching settings, and choose a comparison
policy from a declared library. These decisions are made within each
outer-training partition; the corresponding outer-test participants are not
used to fit or select a procedure.

During \emph{prediction}, the fitted estimators and frozen policies receive the
PPG-derived inputs and declared inference-time features for a held-out segment.
They produce candidate heart-rate estimates and, for a routing procedure, choose
which candidate estimate to return. Held-out reference heart rate and the
label-informed oracle are not available at this stage. A fitted routing policy
can therefore produce estimates in an unlabeled setting, subject to the same
input requirements used during evaluation.

The \emph{retrospective audit} occurs after prediction. It requires the aligned
candidate estimates, each policy's recorded choice, supplied reference heart
rate, and participant and posture identifiers. These records support paired
error comparisons, posture-specific summaries, and uncertainty intervals. The
label-informed oracle is also constructed here by choosing the lowest-error
candidate for each held-out segment; it is a diagnostic benchmark rather than
an input to either fitted router. Accordingly, the audit is a labeled
retrospective analysis. Reconstructing it requires logs of every aligned
candidate estimate and policy choice, not only the estimate ultimately
returned.

\subsection{Compared procedures}
\label{sec:protocol-procedures}

Every retained segment has four aligned candidate heart-rate estimates: one
from each sensor side, the arithmetic mean of those unilateral estimates, and a
learned estimate that combines both sides. The protocol evaluates five
procedures built from this common candidate set. The arithmetic-mean baseline
always returns the mean of the unilateral estimates. Fixed learned bilateral
fusion always returns the learned bilateral estimate; ``fixed'' refers to the
estimator identity, not to a constant HR value. The audited lower-quantile
router uses prediction-time features to choose one of the four estimates on
each segment. The training-selected policy is chosen separately within each
outer-training partition from a declared library of fixed and routing
procedures, so its selected form may differ across outer folds. The
label-informed oracle retrospectively returns the candidate with the smallest
absolute error on each held-out segment. Because its choices use held-out
reference HR, the oracle is a diagnostic benchmark restricted to these four
candidates.

\subsection{Equal-posture participant-macro MAE}
\label{sec:protocol-estimand}

For procedure $\pi$, let $r$ index the three postures, $\mathcal I_r$ the
participants observed in posture $r$, and $\mathcal T_{ir}$ the retained
segments for participant $i$ in that posture. Let $y_{irt}$ be supplied
reference heart rate and $\widehat y^{\pi}_{irt}$ the estimate returned by
$\pi$. The principal quantity is
\begin{equation}
\operatorname{MAE}_{\mathrm{eq}}(\pi)
=
\frac{1}{3}
\sum_{r\in\{\mathrm{lying},\mathrm{sitting},\mathrm{standing}\}}
\frac{1}{|\mathcal I_r|}
\sum_{i\in\mathcal I_r}
\frac{1}{|\mathcal T_{ir}|}
\sum_{t\in\mathcal T_{ir}}
\left|y_{irt}-\widehat y^{\pi}_{irt}\right|.
\label{eq:equal-posture-mae}
\end{equation}

This equal-posture participant-macro MAE first averages absolute error across
segments within a participant--posture cell, then gives participants equal
weight within each posture, and finally gives lying, sitting, and standing
equal weight. A participant with more retained segments therefore receives no
additional weight within a posture. We also report posture-specific
participant-macro MAE before the final averaging step so that an overall result
does not conceal a different posture-specific pattern. Equal weighting of the
three posture means does not make their participant populations identical or
remove compositional differences among them.

The participant sets may differ across postures, so
Equation~\ref{eq:equal-posture-mae} targets the observed population in each
posture rather than a common complete-case cohort. The separate analysis of
participants observed in all three postures targets a different population.
The estimand leaves unobserved postures unfilled and retains the same records
and weights for every procedure; informative posture availability would require
a different analysis. Every retained segment has a supplied reference and all
four candidate estimates, allowing each procedure to be scored on identical
held-out records.

\subsection{Direct comparisons and analysis hierarchy}
\label{sec:protocol-comparisons}

We report comparisons in the units in which they are interpreted. An MAE
reduction relative to arithmetic averaging is the arithmetic-mean baseline's
MAE minus the named procedure's MAE; a positive value favors the named
procedure. An MAE reduction relative to fixed fusion is defined analogously and
is positive when the routing procedure has lower error. The audited-router
minus training-selected-policy MAE is positive when the audited router performs
worse. The training-selected-policy minus oracle MAE is positive when
retrospective candidate selection leaves lower error than the selected policy.
These are paired performance differences on the same held-out segments, not
causal decompositions of why one procedure performed better.

The baseline-relative reductions for fixed learned bilateral fusion, the audited
lower-quantile router, the training-selected policy, and the label-informed
oracle were primary summaries. The audited-router versus training-selected-policy
comparison was primary, while the selected-policy versus oracle comparison was
a primary diagnostic of candidate-restricted hindsight headroom.
Posture-specific audited-versus-selected estimates and single-participant
deletion checks were robustness analyses. Direct comparisons of either routing
procedure with fixed fusion, feature- and policy-library sensitivities, and
nonmean error summaries were conducted after the primary results were fixed and
are labeled post hoc secondary. Switching frequencies and the accounting of
which segments contributed to the audited--selected difference are descriptive.
The interval procedure does not change this hierarchy: a simultaneous interval
cannot convert a post hoc comparison into independent confirmation. When an
interval includes zero, we report that the comparison did not support a
direction; equivalence requires a separate design and margin
\citep{lakens2017equivalence}.

\subsection{Participant-cluster uncertainty}
\label{sec:protocol-uncertainty}

Uncertainty for the MAIBO comparisons is estimated with 10{,}000
participant-cluster bootstrap resamples \citep{field2007clusterbootstrap}. A
sampled participant contributes all of that participant's retained segments and
observed postures. The same resampled participants are used for every procedure,
so the bootstrap preserves the pairing among candidate estimates and policy
outputs. Each replicate recomputes the participant--posture averages, the
equal-posture MAE, and the relevant paired differences.

Primary comparisons and posture-specific robustness estimates use nominal
marginal 95\% percentile intervals. Declared post hoc comparison families use
max-standardized simultaneous 95\% intervals within the stated family. These
intervals summarize uncertainty in the stored held-out predictions and choices:
the outer folds, fitted estimators, hyperparameters, routing settings, and
training-selected policies remain fixed in every resample. They therefore do
not include variability from retraining the estimators, retuning the routers, or
repeating policy selection on a new development sample. The participant, rather
than the segment, is the resampling unit, but the resulting intervals remain
conditional on the completed development pipeline. They should be read as
paired uncertainty summaries for this frozen evaluation, not as coverage for a
new end-to-end training run.

\section{MAIBO case study}
\label{sec:maibo-case-study}
\label{sec:evaluation}

\subsection{Data and analytical population}
\label{sec:maibo-data}

The Multi-posture Asymmetry-aware Intelligent Bilateral Observation (MAIBO)
dataset contains synchronized photoplethysmography (PPG) recorded from rings
worn on both hands during lying, sitting, and standing
\citep{chen2026maibo,chen2026maibozenodo}. We analyze the retained public-release
partition containing 57{,}797 structurally eligible bilateral segments from
1{,}086 participant identifiers. The provider reports 100-Hz acquisition and
nonoverlapping 10-second windows. Each retained record supplies four
1{,}000-sample waveforms---two channels from each side---together with a scalar
session-wise cuff-monitor HR reference. All required arrays and references were
present and finite, and all four candidate estimates were available on every
retained segment.

\input{drafts/tables/table1_population_structure}

The posture populations overlap. Lying contributes 19{,}109 segments from 622
participants, sitting contributes 29{,}028 from 961, and standing contributes
9{,}660 from 356. The primary estimand therefore averages each posture's
observed participant population; it is not a three-posture comparison among the
same 1{,}086 people. The 46 participants observed in all three postures define a
separate complete-posture sensitivity population.

The analysis used the four waveform fields stored in each retained record and
did not resample, resegment, or reapply the provider-described band-pass filter.
Signal summaries were calculated from the supplied arrays, while model-input
channel means and standard deviations were estimated only from the relevant
training rows and then applied to held-out rows. Participant, posture, record,
and segment identifiers were retained for alignment, fold construction,
weighting, and evaluation. The retained totals match the provider's published
training-partition totals, but that agreement does not independently reconstruct
participant membership or the upstream curation history. We also did not
reconstruct the exact rule that assigned each session-wise reference to
individual segments. The reported errors consequently measure agreement with
the supplied HR labels rather than independently verified beat-to-beat HR.

\subsection{Four candidate HR estimates}
\label{sec:maibo-candidates}

Each segment yields four aligned candidate HR estimates. The \emph{side-1
estimate} uses the two PPG channels from the first recorded side, and the
\emph{side-2 estimate} uses the corresponding two channels from the second
side. The \emph{arithmetic-mean baseline} is the mean of those two unilateral
predictions. The fourth candidate is \emph{fixed learned bilateral fusion},
which combines learned representations from both sides before returning one HR
estimate. The side labels preserve the archive's field order; we do not
interpret differences between them as effects of handedness or cuff placement.

For each of three fixed model seeds, the two unilateral predictions, their
arithmetic mean, and the bilateral-fusion prediction were computed on the same
segment. Each candidate's final estimate was then averaged across the three
seeds. Candidate outputs were aligned by participant, posture, and segment
identifier before any router or oracle comparison. Thus, changing the evaluated
procedure changes only which recorded candidate estimate is returned, not the
segments or supplied references on which it is scored.

\subsection{Fixed learned bilateral fusion}
\label{sec:maibo-fixed-fusion}

A shared-weight one-dimensional residual encoder processed each side's
$2\times1{,}000$ PPG array. A seven-sample convolutional stem was followed by
four two-block residual stages with channel widths 32, 64, 128, and 256
\citep{he2016residual}. Global average pooling produced one 256-dimensional
representation for each side. A shared unilateral head used a 256-to-128 hidden
layer, GELU activation, and dropout before producing the corresponding
side-specific estimate. The bilateral head instead received
\begin{equation}
\left[z_1,\ z_2,\lvert z_1-z_2\rvert,\ z_1\odot z_2\right],
\label{eq:maibo-fusion-representation}
\end{equation}
where $z_1$ and $z_2$ are the two learned side representations. A two-layer
fusion head mapped this 1{,}024-dimensional vector to the bilateral estimate.
The architecture therefore performs feature-level bilateral fusion rather than
averaging the final unilateral HR outputs.

The three prediction heads were trained jointly with Smooth-L1 losses and
participant--posture weights aligned with the principal estimand. Learning rate,
weight decay, batch size, and refit epoch were chosen through the inner folds;
normalization statistics were estimated separately within each model's training
rows. Final held-out candidate estimates averaged three fixed seeds. The shared encoder keeps the unilateral and fusion heads within the same
representation family. This feature-level network serves as the fixed learned
bilateral-fusion comparator in every procedure comparison.

\subsection{Audited lower-quantile router}
\label{sec:maibo-audited-router}

For each alternative to arithmetic averaging---side 1, side 2, and bilateral
fusion---development labels measured the segment-level reduction in absolute
error relative to the arithmetic-mean baseline. The audited lower-quantile
router fit one histogram-gradient-boosting quantile regressor per alternative
and estimated the conditional $q=0.20$ quantile of that gain
\citep{koenker1978quantiles,friedman2001boosting}. At prediction time, it chose
the alternative with the largest predicted lower-quantile gain only when that
value exceeded a positive switching margin; otherwise it retained arithmetic
averaging. The margin was selected within outer-training data from
$\{0,0.25,0.50,0.75,1.00\}$ BPM by inner out-of-fold performance. Selection
also required that no posture's development MAE deteriorate by more than 0.50
BPM. These thresholds were engineering choices, not clinical margins.

The router used 38 prediction-time features. Twelve summarized the four
candidate predictions, their disagreements, and variation across prediction
seeds. Twenty-six summarized the supplied PPG arrays through per-channel
amplitude, clipping, first-difference, and spectral measures plus two bilateral
correlations. These signal summaries are study-defined proxies rather than
validated quality indices. The inputs excluded held-out HR, participant
identity, posture, demographics, blood-pressure variables, future segments,
filtered or DC signal fields, and finger identifiers. The lower-quantile score is an engineering heuristic for
conservative switching and carries no distribution-free risk guarantee.

\subsection{Training-selected policy}
\label{sec:maibo-selected-policy}

The comparison policy was selected separately in each outer-training partition
from a fixed library of ten deployment-compatible procedures. The library included constant arithmetic-mean and fixed-fusion rules and a
training-selected fixed candidate. Its learned alternatives comprised ridge,
random-forest, and gradient-boosted mean-gain routers; a participant-balanced
lower-quantile router; an equal-posture mean-gain router with a selected margin;
and two ablations that removed the audited router's positive margin or its
signal-summary inputs. The audited lower-quantile router itself was not
eligible, so this comparison did not reselect the same procedure under a
different name.

Candidate variants and margins were chosen using stitched inner out-of-fold
predictions and equal-posture participant-macro MAE. Constant procedures
required no gain model, while learned routers were refit on all available
outer-training out-of-fold rows after their family and settings were fixed.
Library ties were resolved by prespecified variant, margin, and library order
rather than outer-test performance. Random-forest mean-gain routing was selected
in three outer folds; gradient-boosted mean-gain procedures were selected in the
other two. These fold-local choices form one stitched nested-evaluation pipeline,
not independent replications of the algorithm families.

\subsection{Participant-disjoint development and evaluation}
\label{sec:maibo-nested-evaluation}

Participants were assigned to five outer folds, with four inner folds formed
inside each outer-training partition. A deterministic hash-based ordering and
round-robin allocation within posture-availability patterns approximately
balanced participant counts and posture composition while preserving
participant disjointness. For each outer fold, outer-test participants were
excluded from signal normalization, prediction-model fitting, hyperparameter
and epoch selection, gain-model fitting, switching-margin selection, and
comparison-policy selection. The candidate set, weighting rule, and policy
library were also fixed before the corresponding outer-test losses were
examined.

Prediction-model settings were selected by training on three inner folds and
scoring the fourth. The selected settings were then used to generate
out-of-fold candidate predictions for every outer-training segment. Those
predictions, together with training references and permitted routing features,
formed the gain labels and feature table used to fit routers and select the
policy library member. Each participant was excluded from the inner-fold model that generated its
out-of-fold prediction. Upstream model hyperparameters and refit epochs,
however, had already been chosen using validation outcomes across the four
inner folds. The inner out-of-fold table therefore supports fitting and
selection; it is not an independent estimate of the final pipeline's
performance.

After all settings were fixed, three prediction models were fitted on the full
outer-training partition and applied once to the held-out outer-test
participants. The locked audited router and fold-selected policy then returned
one candidate estimate per outer-test segment without outer-test HR.
Only these held-out losses contributed to the reported MAIBO comparisons. The
five outer-test partitions were stitched after prediction, and uncertainty was
calculated with the fixed-prediction participant bootstrap defined in
Section~\ref{sec:protocol-uncertainty}. This design evaluates generalization to
held-out participants while keeping every fitting and selection decision inside
the corresponding outer-training data.

\section{MAIBO results}
\label{sec:maibo-results}
\label{sec:results}

All comparisons use the same stitched outer-test predictions, supplied HR
labels, and participant--posture weighting. They therefore change procedure
outputs rather than the evaluation population. Table~\ref{tab:maibo-principal-results}
reports absolute MAE, paired comparisons, and analysis status before the
subsections interpret each contrast. The post hoc and descriptive analyses below reuse the stored records; no
prediction model was retrained and no routing policy was reselected. The
primary questions are whether the audited router improves on averaging and
whether the training-selected policy improves on the audited router;
comparisons against fixed fusion retain their post hoc status.

\subsection{Did the audited router beat arithmetic averaging?}
\label{sec:maibo-router-vs-average}

\begin{table}[!ht]
  \caption{Principal MAIBO equal-posture participant-macro MAE results against
  supplied HR labels. Absolute MAE values are point estimates. Positive
  reductions favor the named procedure. Baseline-relative comparisons use
  nominal marginal 95\% participant-cluster intervals. Comparisons with fixed
  learned bilateral fusion are post hoc and use nominal simultaneous 95\%
  intervals.}
  \label{tab:maibo-principal-results}
  \centering
  \footnotesize
  \setlength{\tabcolsep}{3.4pt}
  \renewcommand{\arraystretch}{1.13}
  \begin{tabularx}{\linewidth}{@{}
    >{\raggedright\arraybackslash}p{0.25\linewidth}
    >{\centering\arraybackslash}p{0.13\linewidth}
    >{\raggedright\arraybackslash}X@{}}
    \toprule
    Procedure & MAE (BPM) & Comparison evidence and analysis status \\
    \midrule
    Arithmetic-mean baseline
      & 3.187
      & Reference procedure. \\
    Fixed learned bilateral fusion
      & 2.933
      & Versus averaging: $+0.254$ $[0.188,\,0.322]$ (primary). \\
    Audited lower-quantile router
      & 2.949
      & Versus averaging: $+0.239$ $[0.181,\,0.302]$ (primary); versus fixed fusion: $-0.015$ $[-0.086,\,0.055]$ (post hoc). \\
    Training-selected policy
      & 2.813
      & Versus averaging: $+0.374$ $[0.295,\,0.463]$ (primary); versus fixed fusion: $+0.120$ $[0.050,\,0.191]$ (post hoc). \\
    Label-informed oracle
      & 2.219
      & Versus averaging: $+0.969$ $[0.876,\,1.074]$ (primary diagnostic); selected-policy minus oracle MAE: $0.595$ $[0.558,\,0.638]$ (primary diagnostic). \\
    \bottomrule
  \end{tabularx}
\end{table}

Yes. The audited lower-quantile router reduced equal-posture
participant-macro MAE by 0.239 BPM relative to the arithmetic-mean baseline,
with a nominal marginal 95\% interval of $[0.181,\,0.302]$ BPM
(Table~\ref{tab:maibo-principal-results}). Its absolute MAE was 2.949 BPM,
compared with 3.187 BPM for arithmetic averaging. This primary comparison
supports lower error for the audited router under the prespecified participant
and posture weighting. Because the candidate set also contained a stronger
fixed estimator, the comparison alone cannot attribute that gain to segment-wise
switching.

\subsection{Did it improve on tested fixed fusion?}
\label{sec:maibo-router-vs-fixed}

The fixed learned bilateral-fusion estimator reduced MAE by 0.254 BPM relative
to arithmetic averaging, with a nominal marginal 95\% interval of
$[0.188,\,0.322]$ BPM, and had an absolute MAE of 2.933 BPM. In the post hoc
direct comparison, the audited router's reduction relative to fixed fusion was
$-0.015$ BPM, with a nominal simultaneous 95\% interval of
$[-0.086,\,0.055]$ BPM. The negative point estimate corresponds to 0.015 BPM
higher MAE for the audited router. Because the interval included zero, the
evidence did not favor either procedure directionally. The table rounds the
absolute MAEs; the paired contrast and its interval control this comparison.
The interval is compatible with small advantages in either direction and is not
an equivalence test.

\subsection{Did the training-selected policy outperform the audited router?}
\label{sec:maibo-selected-vs-audited}

Yes. The training-selected policy had an absolute MAE of 2.813 BPM. In the
primary paired comparison, the audited router's MAE exceeded it by 0.135 BPM
(nominal marginal 95\% interval $[0.093,\,0.187]$ BPM). The selected policy
also reduced MAE by 0.374 BPM relative to arithmetic averaging
($[0.295,\,0.463]$ BPM). On the common outer-test segments, the declared
fold-local training-and-selection pipeline therefore outperformed the audited
lower-quantile router. Because different policy families were selected across
outer folds, this result concerns the complete selection pipeline rather than a
single tree-model family.

The label-informed oracle had an absolute MAE of 2.219 BPM, leaving a
selected-policy minus oracle difference of 0.595 BPM
($[0.558,\,0.638]$ BPM). This primary diagnostic measures retrospective
headroom among the four candidates and separates candidate complementarity from
the performance realized by prediction-time selection. Recovering any part of that headroom at
prediction time would require a separate model and evaluation.

\subsection{Did it outperform tested fixed fusion?}
\label{sec:maibo-selected-vs-fixed}

In the post hoc paired analysis, the training-selected policy reduced MAE by
0.120 BPM relative to fixed learned bilateral fusion, with a nominal
simultaneous 95\% interval of $[0.050,\,0.191]$ BPM. The policy was selected
without outer-test outcomes, but the fixed-fusion comparison was introduced
after the primary results were fixed. The simultaneous interval controls the
declared post hoc family but does not alter that chronology. This is exploratory
within-dataset evidence for the tested comparator. Confirmation requires a prespecified
comparison on independent test data.

\subsection{Posture and influence robustness}
\label{sec:maibo-posture-robustness}

\begin{figure}[!htb]
  \centering
  \includegraphics[width=\linewidth]
    {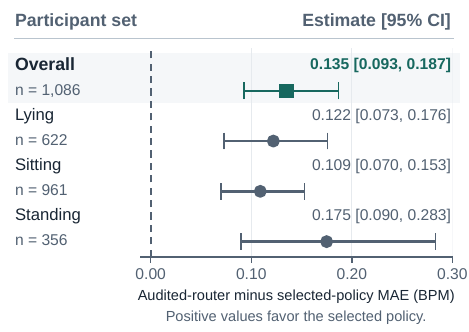}
  \caption{MAE of the audited router minus MAE of the training-selected policy
  overall and by posture. Positive values favor the training-selected policy. Bars are
  nominal marginal 95\% participant-cluster intervals with predictions and
  policies fixed. Posture populations overlap, and the four intervals do not
  form a simultaneous family.}
  \label{fig:audited-vs-selected}
\end{figure}

The audited-router minus selected-policy MAE difference was positive overall
and in each observed posture population (Figure~\ref{fig:audited-vs-selected}).
The posture-specific estimates were 0.122 BPM for lying
($[0.073,\,0.176]$), 0.109 BPM for sitting ($[0.070,\,0.153]$), and 0.175 BPM
for standing ($[0.090,\,0.283]$). These are marginal intervals for overlapping
participant sets, not a simultaneous three-posture statement or a repeated
within-person comparison over the full cohort.

Deleting each participant in turn kept the overall difference positive; the
1,086 leave-one-participant-out values ranged from 0.121 to 0.138 BPM, with a
maximum absolute shift of 0.0146 BPM. Each value recomputes the comparison
after omitting one participant; it is an influence analysis rather than
outcome-based filtering. This check shows that the overall direction
was not driven solely by one participant. In the separate 46-participant
complete-posture sensitivity population, the participant-level three-posture
difference had a mean of 0.112 BPM and a median of 0.053 BPM. That sensitivity
addresses a different population and does not convert the primary analysis into
a full-cohort within-person result.

\FloatBarrier

\subsection{What pattern produced the audited--selected difference?}
\label{sec:maibo-gap-pattern}

The two procedures differed sharply in how often they left arithmetic
averaging. The audited router selected a nonbaseline estimate on 3,018 of 57,797
segments (5.22\%). The training-selected policy did so on 16,530 segments
(28.60\%). These raw segment-level frequencies describe routing behavior; the
performance analysis uses participant--posture weights, and an optimal
switching rate would require a separate study.

The descriptive accounting localized most of the positive audited-router excess
error to segments where the selected policy improved on averaging while the
audited router retained it. This missed-beneficial category contributed
$+0.2009$ BPM (nominal marginal 95\% interval $[0.1793,\,0.2249]$ BPM).
Nonbeneficial selected-policy deviations offset part of that contribution,
contributing $-0.1052$ BPM ($[-0.1155,\,-0.0957]$ BPM). The offsets explain why
the largest positive component exceeded the signed net difference. The
missed-beneficial component was also the largest positive contribution in each
outer fold and each posture-specific summary.

The pattern supports one hypothesis: the audited router's conditional
20th-percentile objective and positive switching margin were too conservative
for minimizing mean absolute error in this dataset. The selected procedures
used mean-gain tree models, but model family, feature use, weighting, and
fold-local selection also differed. A causal test would prespecify a change to
the objective or margin and evaluate it on new held-out data.

\subsection{Practical magnitude}
\label{sec:maibo-practical-magnitude}

The principal audited-router versus selected-policy difference was 0.135 BPM,
and the post hoc selected-policy versus fixed-fusion difference was 0.120 BPM.
These are small changes in mean estimation error. In a separate post hoc family,
the selected policy also had lower macro-median and macro-P90 error than fixed
fusion, but its macro-P95 and 5- and 10-BPM exceedance intervals included zero.
The evidence therefore concerns mean estimation error rather than uniform
improvement across the reported tail outcomes. The 5- and 10-BPM cutoffs were
operational summaries, and the study measured neither clinical outcomes nor a
deployment decision. The practical importance of these effect sizes therefore
depends on use-specific requirements established outside this analysis.

\section{Known-truth evaluation of the interval procedure}
\label{sec:simulation}

\subsection{Question}
\label{sec:simulation-question}

The MAIBO analysis provides held-out labels, but the population truth behind
its confidence intervals is unknown. We therefore ran a separate synthetic
study asking a narrower question: when the relevant population values are
known, do interval-supported conclusions agree with them? Population truth was
computed analytically and withheld from the conclusion rule, which received only
test-sample estimates and intervals. The study uses designed losses rather than
PPG waveforms, so its scope is the statistical conclusion rule. MAIBO
measurements, fitted models, and cross-device transportability require separate
empirical validation. Table~\ref{tab:simulation-design-results} summarizes the design
and headline outcomes.

\begin{table}[!ht]
  \caption{Known-truth simulation design and headline outcomes. Rates use the
  endpoint-specific denominators defined in Section~\ref{sec:simulation-endpoints}.
  Max-standardized intervals improved joint reliability and reduced incorrect
  supported conclusions, while producing more unresolved outputs and lower
  adverse synthetic-domain detection under the designed conditions.}
  \label{tab:simulation-design-results}
  \label{tab:challenge-main}
  \centering
  \footnotesize
  \renewcommand{\arraystretch}{1.12}

  \begin{tabularx}{\linewidth}{@{}
    >{\raggedright\arraybackslash}p{0.27\linewidth}
    >{\raggedright\arraybackslash}X@{}}
    \toprule
    \multicolumn{2}{@{}l}{\textit{Panel A: design}} \\
    \midrule
    Conditions & 108 total: 96-condition main grid and 12 rare-shock stress conditions \\
    Repetitions & 200 independent development/test repetitions per condition; 21,600 total \\
    Samples & 200 development participants; independent test samples of 60, 200, or 1,000 participants \\
    Varied factors & Synthetic-domain availability, cue quality, population performance profile, test size, and rare-shock setting \\
    Paired views & Restricted and expanded feature sets evaluated on the same test participants \\
    Uncertainty & 999 participant-cluster bootstrap draws per repetition \\
    Interval procedures & Marginal percentile and max-standardized simultaneous intervals over 24 quantities \\
    \bottomrule
  \end{tabularx}

  \vspace{0.8em}

  \begin{tabularx}{\linewidth}{@{}
    >{\raggedright\arraybackslash}X
    >{\centering\arraybackslash}p{0.20\linewidth}
    >{\centering\arraybackslash}p{0.22\linewidth}@{}}
    \toprule
    \multicolumn{3}{@{}l}{\textit{Panel B: headline outcomes}} \\
    \midrule
    Endpoint & Marginal & Max-standardized \\
    \midrule
    Joint coverage & 73.93\% & 93.62\% \\
    Any incorrect supported conclusion & 2.27\% & 0.45\% \\
    Unresolved output & 5.65\% & 6.86\% \\
    Adverse synthetic-domain detection & 93.00\% & 85.69\% \\
    \bottomrule
  \end{tabularx}
\end{table}
\FloatBarrier

\subsection{Design}
\label{sec:simulation-design}

The design specified its aims, data-generating mechanisms, estimands, methods,
and performance measures before the reported repetitions
\citep{morris2019simulation}. Each of 108 conditions was repeated 200 times,
yielding 21{,}600 independent
development/test repetitions. Every repetition used 200 development
participants and an independent test sample of 60, 200, or 1{,}000
participants. The 96-condition main grid crossed 16 population-performance
profiles, three test sizes, and two observation structures: complete
observation of three synthetic domains or missing-completely-at-random domain
availability. Twelve additional conditions repeated four designated profiles
under bounded rare participant shocks. The profiles varied cue quality,
fixed-procedure performance, opportunities for selection, overall-versus-domain
conflict, and decision-boundary proximity.

Each repetition produced restricted and expanded feature views on the same test
participants. A finite policy library was evaluated on the development sample;
the selected policy was then frozen and scored on the independent test sample.
Participant-cluster resampling retained every sampled participant's observed
synthetic domains and opportunities. These choices test the interval and
conclusion layer under controlled heterogeneity, rather than reproducing the
nested MAIBO training pipeline.

\subsection{Endpoints and interval procedures}
\label{sec:simulation-endpoints}

The marginal procedure formed a separate 95\% participant-cluster percentile
interval for each reported quantity and made no familywise coverage claim. The max-standardized procedure used one bootstrap critical value from the
maximum standardized deviation across 24 quantities. The family comprised six
overall quantities, three domain-specific values for the prespecified policy,
and three for the selected policy under each of the two paired feature views.

Four endpoints describe distinct properties. \emph{Joint coverage} requires all
24 analytic population values to fall inside their intervals in a repetition.
\emph{Any incorrect supported conclusion} records whether at least one formal,
interval-backed statement contradicts analytic truth. Both are repetition-level
outcomes with 21{,}600 observations. An \emph{unresolved output} occurs when the
rule withholds an overall directional conclusion because the intervals are
insufficient; it is not a missing prediction. This endpoint is counted for both
feature views, giving 43{,}200 paired outputs. \emph{Adverse synthetic-domain
detection} is evaluated in the 8{,}400 feature-view outputs with at least one
truly adverse value for the prespecified policy; detection requires an interval
upper bound below the operational domain margin in a truly adverse domain. The
overall tolerance and domain margin are analysis thresholds, not clinical
thresholds.

\subsection{Results}
\label{sec:simulation-results}

Max-standardized intervals increased joint coverage from 73.93\%
(15{,}968/21{,}600) to 93.62\% (20{,}221/21{,}600) and reduced repetitions with
any incorrect supported conclusion from 2.27\% (490/21{,}600) to 0.45\%
(98/21{,}600). The same procedure increased unresolved outputs from 5.65\%
(2{,}441/43{,}200) to 6.86\% (2{,}965/43{,}200) and reduced adverse
synthetic-domain detection from 93.00\% (7{,}812/8{,}400) to 85.69\%
(7{,}198/8{,}400). The stricter interval family therefore improved the two
reliability endpoints while reducing decisiveness and degradation sensitivity.

\subsection{Interpretation}
\label{sec:simulation-interpretation}

The two procedures serve different priorities. Max-standardized intervals
better protected the 24-quantity report against joint coverage failure and
incorrect supported claims, whereas marginal intervals more often produced a
conclusion and detected adverse synthetic-domain values. Neither procedure dominated all four endpoints. The trade-off makes interval
choice an analysis decision: max-standardized intervals favor joint reliability,
whereas marginal intervals favor decisiveness and adverse synthetic-domain
sensitivity.

\section{Discussion}
\label{sec:discussion}

Comparator choice determines what an observed improvement can support. In
MAIBO, the audited lower-quantile router improved on arithmetic averaging. Its
post hoc comparison with fixed learned bilateral fusion had an interval that
included zero, while the primary comparison favored the training-selected
policy over the audited router. A separate post hoc analysis favored the selected
policy over the tested fixed-fusion model. These comparisons support different
claims: improvement over a weak baseline, a difference between two routing
procedures, and exploratory evidence relative to one fixed comparator. They do
not identify a universally best model family. A router-versus-average result can
over-credit adaptive selection when the same improvement is available from
fixed fusion, while one router's failure against that estimator leaves other
selection procedures open. The known-truth simulation shows the same principle
at the uncertainty layer: stronger joint control changes which conclusions the
evidence can support.

Routing was examined because the four candidate procedures can make different
errors on the same segment, allowing inference-time features to identify useful
switches. It remains a constrained strategy for using bilateral information: routing
chooses among completed candidates, whereas joint fusion can learn a broader
continuous mapping from both sensor representations.
The tested fixed-fusion procedure already combines learned representations from
both sensor sides, and another joint architecture could learn the same
conditional structure directly. With no communication, energy, or computation
constraint making routing necessary, the post hoc selected-policy result applies
only to the specified fixed-fusion architecture. The label-informed oracle is
similarly restricted to the four recorded candidates and measures retrospective
headroom within that set. A broader model comparison could change both the
routing advantage and the oracle gap. The transferable contribution is the
evaluation requirement: compare adaptive selection with a declared fixed
alternative and a training-selected procedure on the same held-out participants
before crediting adaptive complexity.

The switching pattern offers one plausible explanation for the audited router's
higher error. It left arithmetic averaging on 5.22\% of segments, compared with
28.60\% for the selected policy. The largest positive contribution to their MAE
difference came from segments where the selected policy improved on averaging
while the audited router retained it. This pattern is consistent with the
conditional 20th-percentile objective and positive switching margin being too
conservative for mean-error minimization. The fold-selected procedures instead
optimized mean gain with tree models, providing a concrete competing design
choice for later testing.

The observed pattern does not isolate that mechanism. The procedures also
differed in model family, features, weighting, margin construction, and
fold-local selection, and nonbeneficial selected-policy switches offset part of
the gain. Better models or sensors could also change the ordering. If one fixed
estimator became best on nearly every segment, routing and the
candidate-restricted oracle would offer little additional value. If candidate
errors remained complementary, useful routing would still require
prediction-time features that identify the better estimate. A factorial comparison could vary objective, margin, and feature set while
holding the candidate predictions and evaluation budget fixed. A future
comparison should prespecify the routing objective and switching rule, then test the
proposed change on new held-out data.

The immediate user is a wearable-system developer or evaluator deciding which
component merits further work. A router that beats arithmetic averaging may
prompt a comparison with fixed fusion; a reproducible selected-policy advantage
would motivate a prespecified evaluation of that policy. This evidence guides
development but does not itself justify replacing a wearable system. The
intended route to health impact is evaluation evidence, a model-development
decision, independent analytical validation, and clinical validation in a
specified context of use. This ordering follows the distinction between
analytical and clinical validation for digital measures
\citep{goldsack2020v3}. The present study addresses the first step by calibrating which development
claim the evidence supports. Patient outcomes, clinical decisions, safety, development cost, return on investment,
and time to benefit were outside its scope. That boundary matters because a statistically supported comparison is not, by
itself, a deployment recommendation. The same protocol can inform
sensor-site selection, modality routing, or estimator fallback when all
candidates are evaluated on aligned labeled examples and development is
separated from testing. Logged-action data with unobserved alternatives require
a different design.

Several limitations bound the empirical conclusion. MAIBO is one retained
dataset collected under controlled lying, sitting, and standing conditions, and
the procedure ordering lacks replication on another device, population, or
free-living acquisition. Only 46 participants contributed all three postures,
so the complete-posture analysis is a sensitivity check rather than evidence of
full-cohort within-person robustness. The study tested one fixed-fusion
architecture, and its comparison with the training-selected policy was post
hoc. Participant-cluster intervals condition on stored predictions, fitted
settings, and selected policies, omitting retraining, retuning, and reselection
variability. Participant membership and session-to-segment reference assignment
were not independently reconstructed, so the errors remain tied to the supplied
HR labels. The known-truth simulation tests the conclusion rule rather than
external physiological performance. A confirmatory study should predefine the
candidate estimators, fixed comparator, policy library, weighting rule,
clinical or operational endpoints, and selected-versus-fixed contrast before
inspecting independent test outcomes. It should fit and select procedures only
on development participants and lock them before evaluation. The release for
that study should retain aligned predictions and reference HR for every
candidate. Evaluation should use participant-disjoint test data from additional
devices, populations, and movement conditions, including settings with more
motion and signal noise. Those studies should connect estimation performance to
use-specific operational or clinical endpoints. Repeating the full training and selection pipeline is
necessary when the intended uncertainty statement covers pipeline variability
rather than fixed predictions alone.

\section{Conclusion}
\label{sec:conclusion}
An adaptive router's improvement over arithmetic averaging does not establish
value beyond a stronger fixed estimator, while failure of one router to do so
does not rule out useful adaptive selection.
In MAIBO, the audited lower-quantile router improved on averaging without
showing a directional advantage over tested fixed fusion; the training-selected
policy outperformed the audited router, but its fixed-fusion advantage was post
hoc and confined to this dataset.
The router's low switching rate and missed beneficial switches are consistent
with its objective and margin being too conservative for mean-error
minimization, but differences in model family, features, weighting, and
selection prevent a causal attribution.
Claims that adaptive complexity adds value should therefore require comparison
with a prespecified fixed alternative and a policy selected only from
development participants under the same held-out estimand, followed by
confirmation on independent labeled data.

\section*{Data, code, ethics, and disclosures}

\paragraph{Data and code availability.}
The MAIBO Version V1 dataset is publicly available through Zenodo
\citep{chen2026maibozenodo} and is not redistributed with this release. The
release contains the manuscript source, bibliography, and documentation of the
methods, secondary analyses, and simulation design. It also contains LaTeX
sources for the three main tables and Python code with frozen JSON inputs for
regenerating Figure~\ref{fig:audited-vs-selected} from the reported values. Unavailable
computational artifacts include the original MAIBO training and inference code,
trained model states, participant-level candidate predictions, reference-HR
arrays, scripts for recalculating table values or real-data intervals,
executable simulation code, and repetition-level simulation records. The
release supports manuscript compilation, method inspection, and display
regeneration from frozen aggregate values. End-to-end retraining and independent
recomputation of the real-data intervals or simulation results remain outside
its scope.

\paragraph{Institutional ethics determination.}
On September 4, 2026, the Dartmouth College Committee for the Protection of
Human Subjects issued a Determination of Not Human Subjects Research for this
research activity under its then-current working title. The determination
stated that the project used publicly released participant-level datasets and
that the research team did not receive direct identifiers or an
identity-linkage key, attempt re-identification, or link the records to
identifiable external data. The letter did not assign a protocol or
determination number.

\paragraph{Generative AI use.}
Generative AI tools assisted with language editing, LaTeX preparation, and the
drafting or debugging of supplementary analysis and reproducibility code. The
authors reviewed and revised all tool-assisted text and code, checked citations,
analyses, and reported values against the source records, and are responsible
for the manuscript and released materials.

\clearpage

\bibliographystyle{plainnat}
\bibliography{ref}

\end{document}

%% file: drafts/tables/table1_population_structure.tex
\begin{table}[t]
  \caption{MAIBO analytical population and participant-disjoint evaluation structure. Posture populations overlap; the 46 complete-posture identifiers form a separate sensitivity population rather than the primary cohort.}
  \label{tab:maibo-population-structure}
  \centering
  \footnotesize
  \setlength{\tabcolsep}{3.2pt}
  \renewcommand{\arraystretch}{1.12}
  \begin{tabularx}{\linewidth}{@{}
    >{\raggedright\arraybackslash}p{0.29\linewidth}
    >{\centering\arraybackslash}p{0.16\linewidth}
    >{\centering\arraybackslash}p{0.15\linewidth}
    >{\raggedright\arraybackslash}X@{}}
    \toprule
    Element & Participants/folds & Segments & Role \\
    \midrule
    \multicolumn{4}{@{}l}{\textit{Observed data}} \\
    Overall retained analytical partition & 1,086 & 57,797 & Primary MAIBO analysis \\
    Lying & 622 & 19,109 & Posture-specific estimate \\
    Sitting & 961 & 29,028 & Posture-specific estimate \\
    Standing & 356 & 9,660 & Posture-specific estimate \\
    Complete-three-posture subset & 46 & -- & Separate sensitivity population \\
    \addlinespace
    \multicolumn{4}{@{}l}{\textit{Nested evaluation}} \\
    Outer folds & 5 & -- & Participant-disjoint held-out evaluation \\
    Inner folds & 4 per outer split & -- & Tuning and policy selection within outer training \\
    \bottomrule
  \end{tabularx}
\end{table}